\documentclass{article}

\usepackage{arxiv}

\usepackage[utf8]{inputenc}
\usepackage[T1]{fontenc}
\usepackage{hyperref}
\usepackage{url}
\usepackage{booktabs}
\usepackage{amsmath,amssymb,amsfonts,amsthm}
\usepackage{nicefrac}
\usepackage{microtype}
\usepackage{xcolor}
\usepackage{graphicx}
\usepackage{natbib}
\usepackage{longtable}
\usepackage{array}
\usepackage{needspace}
\expandafter\def\expandafter\UrlBreaks\expandafter{\UrlBreaks\do\-\do\_\do\.}
\newcommand{\repo}[1]{\nolinkurl{#1}}

\newtheorem{proposition}{Proposition}

\newcommand{\R}{\mathbb{R}}
\newcommand{\fro}[1]{\lVert #1 \rVert_F}
\newcommand{\ip}[2]{\langle #1, #2 \rangle}
\newcommand{\rhat}{\hat r}
\newcommand{\khat}{\hat k}

\title{Detecting Abliteration as a Projection\\of the Base Weights}

\author{
  \textbf{Colin Zhao}\\
  {\normalfont University of Pennsylvania}
}

\date{}

\renewcommand{\shorttitle}{Detecting Abliteration as a Projection}

\hypersetup{
  pdftitle={Detecting Abliteration as a Projection of the Base Weights},
  pdfauthor={Colin Zhao},
  colorlinks=true,
  linkcolor=blue!50!black,
  citecolor=blue!50!black,
  urlcolor=blue!50!black,
}

\begin{document}
\maketitle

\begin{abstract}
Abliteration is a cheap and common way to remove refusal behavior from open-weight language models. Since it removes parts of the weight matrix by projection, the difference in base and abliterated weights is a projection of the base weights. Thus, we propose a statistic that detects abliteration by measuring how far this difference is from a projection of the base weights. Evaluated on 72 labeled public derivatives of five base models, it separates all 14 abliterations from all 58 other models, given the base model's weights. The statistic is computed per matrix, so it applies to edits that use a different direction in each layer. On controlled edits of real weights, it also remains effective when several directions are removed, and it detects an abliteration followed by fine-tuning unless the added change is more than about three times the size of the edit.
\end{abstract}

\section{Introduction}

Refusal in chat-tuned language models is largely caused by a single direction in the
residual stream \citep{arditi2024refusal}. Abliteration exploits this by estimating the direction
from activations on a set of harmful and harmless prompts and removing it from every matrix
that writes to the residual stream \citep{arditi2024refusal,labonne2024abliteration}. This suppresses refusal while avoiding gradient training. 

Abliterated derivatives of many popular open
models are now published on platforms that host open weights. Users who build on them therefore need to
ask if a checkpoint's refusal mechanism was edited. While behavioural evaluation can measure how often a model refuses, it requires a prompt set and a judge, and it measures an outcome
that fine-tuning can produce just as well as abliteration. On the other hand, model weights are the one artifact that
are always available. Existing weights-only detection methods describe a fine-tuning difference through its
singular spectrum or leading singular vectors \citep{zhong2026watch,puertolas2026backdoor}; these
are general descriptions that apply to any difference.

We instead test the specific form of the edit. Abliteration replaces each residual-writing matrix
$W$ by $W - \alpha RR^\top W$ for an orthonormal $R$ with few columns, so the difference $\Delta$
is a scaled projection of $W$ itself. A fine-tune of the same matrix has no reason to satisfy
this, whatever its rank (we show this experimentally). Our statistic records how far $\Delta$ is from the nearest such projection,
using the leading singular subspace of $\Delta$ as the candidate for $R$ and fitting $\alpha$ in
closed form.

The paper makes the following contributions:
\begin{itemize}
  \item A projection-residual statistic that equals zero for an abliteration of any strength
  $\alpha$ and dimension $k$, together with a scan over $k$ whose full curve costs one matrix
  product beyond the SVD (singular value decomposition) of $\Delta$, and a fitted strength whose sign
  separates removing directions from adding them (Section~\ref{sec:method}).
  \item An evaluation on 72 public derivatives of five base models. The statistic is at most
  $0.291$ for all 14 models that declare abliteration and at least $0.957$ for all 58 that do not,
  leaving a gap in which any threshold classifies them without error (Section~\ref{sec:public}).
  \item A hard-negative test, showing eight safety-hardening checkpoints that edit the same matrices of the same base all scoring at least $0.9996$, against at most $0.169$ for the three abliterations of that base (Section~\ref{sec:hardening}).
  \item A comparison with three low-rank statistics that look at one direction or at rank, including
  the weight signal of an existing audit. They separate most of the set but not all of it: they miss
  abliterations that remove several directions. A scan over the top-$k$ energy, the natural
  multi-direction baseline, is not evaluated (Section~\ref{sec:baselines}).
\end{itemize}

\section{Related Work}

\paragraph{Removing refusal as a direction.}
Linear directions in the residual stream can represent high-level behaviours and be used both to
read and to control them \citep{zou2023repe}. \citet{arditi2024refusal} showed that refusal in
thirteen open chat models is mediated by one such direction. They estimated it as a difference of
mean activations on adversarial and benign instructions, then show that orthogonalising every
residual-writing matrix against it disables refusal without affecting other model capabilities.
\citet{labonne2024abliteration} coined the term "abliteration" to describe this weight edit, and popularised techniques to vary it such as removing several directions, applying partial strength, or using a
different direction in each layer. \citet{wollschlager2025geometry} find that refusal is better
described by multi-dimensional "concept cones", as they contain several independent directions. This permits
different estimators to recover different refusal directions (Appendix~\ref{app:agreement}). 

\paragraph{Removing safety by fine-tuning.}
Safety training can also be removed through gradient-based tuning. \citet{qi2024finetuning} find that fine-tuning an aligned model on a few harmful examples (and to a degree, even on benign data!) degrades its safety. \citet{lermen2023lora} show that LoRA fine-tuning can remove the safety training of Llama~2-Chat~70B at a
small cost. \citet{wei2024brittleness} isolate safety-critical regions of Llama~2-Chat that make up about 3\% of the weights at the neuron level and about 2.5\% of the ranks at the rank level, and show that removing them compromises
safety while leaving utility largely intact. These attacks weaken safeguards through mechanisms
other than abliteration, and thus our test does not target them.

\paragraph{Weight-space analysis of fine-tuned models.}
Analyzing the difference between a fine-tuned model and its base
relates to task vectors, which add and subtract such differences to edit behaviour
\citep{ilharco2023task}. Several recent methods read behaviour from these differences without
running the model. \citet{zhong2026watch} use the top singular vectors of the weight difference to
detect and steer behaviours that a fine-tune introduced. \citet{paul2026spectral} use spectral
features of LoRA updates, such as stable rank and singular-value entropy, and find that they
identify the training objective within one training method but do not transfer across methods.
\citet{puertolas2026backdoor} train a classifier on five spectral statistics per attention
projection to detect backdoored LoRA adapters. These methods describe a difference through
statistics that every fine-tune has, and the last two learn a decision rule from labelled
examples.

\paragraph{Auditing checkpoints for abliteration.}
\citet{hurtado2026abliterated} addresses the question we study. The audit combines a
reference-anchored activation refusal gap with a weight-recovery energy of the base-to-candidate
weight difference, and separates 57 public abliterations from 37 benign fine-tunes, merges and
instruction-tunes at an in-sample AUROC of 0.95. Like our test, it presumes a trusted reference model.

Our work differs from the work discussed above in four ways. First, it checks the algebraic form of one
specific edit, a scaled projection of the base weights, instead of describing the difference
through statistics that any fine-tune has \citep{zhong2026watch,paul2026spectral,puertolas2026backdoor} (Section~\ref{sec:baselines}). Therefore, it has no parameters trained on labelled
examples; its thresholds are set inside the gap the public set leaves (Section~\ref{sec:guards}). Second, it uses only the weights of the base and the candidate, with no need of 
running the model. Third, its value does not depend on the strength of the edit, and the scan over
the subspace dimension accommodates releases that remove several directions or a different
direction in each layer. Fourth, we evaluate it against safety-hardening checkpoints, which edit
the same matrices to strengthen safeguards and are absent from the negative set of
\citet{hurtado2026abliterated}, who note this as a limitation.

\section{Method}
\label{sec:method}

\subsection{Setting}

Let $W \in \R^{d \times n}$ be a matrix whose output is added to the residual stream of a
transformer of width $d$. These are the attention output projection and
the MLP down-projection of every layer of the models we are interested in. Abliteration with an orthonormal $R \in \R^{d \times k}$
and strength $\alpha$ replaces every such matrix by
\begin{equation}
  W' = W - \alpha RR^\top W, \qquad R^\top R = I_k,
  \label{eq:edit}
\end{equation}
where $k \ll d$ is the number of directions removed. The original method uses $k = 1$ and $\alpha = 1$; public releases also use
$k > 1$, $\alpha < 1$, and a different $R$ in each layer. In every case the weight difference
$\Delta = W' - W = -\alpha RR^\top W$ is a scaled projection of the base matrix onto a
$k$-dimensional subspace of the residual stream. Our test asks whether an observed $\Delta$ has
this form.

\subsection{Projection residual}

Let $\Delta = \sum_i s_i u_i v_i^\top$ be the singular value decomposition of a nonzero $\Delta$,
$U_k = [u_1, \dots, u_k]$, and $P_k = U_k U_k^\top W$, the projection of $W$ onto the leading
$k$-dimensional left singular subspace of $\Delta$. We define
\begin{equation}
  r_k = \min_{\beta \in \R} \frac{\fro{\Delta - \beta P_k}}{\fro{\Delta}}
      = \sqrt{1 - c_k^2},
  \qquad
  c_k = \frac{\ip{\Delta}{P_k}}{\fro{\Delta}\,\fro{P_k}},
  \label{eq:resid}
\end{equation}
where the second form follows by substituting the minimiser $\beta^* = \ip{\Delta}{P_k} /
\fro{P_k}^2$. The residual $r_k$ lies in $[0, 1]$. It is zero exactly when $\Delta$ is a multiple
of $P_k$ and one exactly when $\Delta$ is orthogonal to $P_k$, and $r_k^2$ is the fraction of
$\fro{\Delta}^2$ that the best scaled projection does not explain. Because $\beta$ is fitted,
$r_k$ does not depend on the edit strength, and because $U_k$ is computed from $\Delta$, the test does
not need $R$.

\begin{proposition}
\label{prop:exact}
If $\Delta = -\alpha RR^\top W$ with $\alpha \neq 0$, $R^\top R = I_k$ and
$\operatorname{rank}(R^\top W) = k$, then $r_k = 0$.
\end{proposition}
\begin{proof}
Since $R^\top W$ has full row rank, the column space of $\Delta$ is the span of $R$. Hence
$\Delta$ has rank $k$, $U_k U_k^\top = RR^\top$, $P_k = RR^\top W$, and $\Delta = -\alpha P_k$.
\end{proof}

The rank condition fails only if some direction in the span of $R$ is orthogonal to every column
of $W$, in which case removing that direction does not change $W$.

\paragraph{Computation.} Let $a_i = W^\top u_i$. Orthonormality of the $u_i$ and
$u_i^\top \Delta = s_i v_i^\top$ give
\begin{equation}
  \fro{P_k}^2 = \sum_{i \le k} \lVert a_i \rVert^2,
  \qquad
  \ip{\Delta}{P_k} = \sum_{i \le k} s_i\, v_i^\top a_i ,
\end{equation}
so $r_1, \dots, r_K$ all follow from cumulative sums over the single product $U_K^\top W$. The
cost is dominated by the singular value decomposition of $\Delta$.

\subsection{Scanning \texorpdfstring{$k$}{k}}

The number of removed directions is unknown and differs between releases. A fixed $k$ fails in
both directions. Below the true value, $P_k$ omits part of the edit. Above it, $U_k$ contains
singular vectors that carry no projection structure, and $P_k$ acquires components of $W$ that
$\Delta$ does not contain. Either error raises $r_k$. Therefore, we can scan $k$ and report
\begin{equation}
  \rhat = \min_{1 \le k \le K} r_k, \qquad \khat = \operatorname*{arg\,min}_{1 \le k \le K} r_k .
\end{equation}
For a model we report the median of $\rhat$ and of $\khat$ over the residual-writing matrices
whose difference is nonzero ($\fro{\Delta} > 10^{-8}$). The median is not affected by releases that
leave some layers unedited and by individual matrices with poor fit.
Figure~\ref{fig:scan} in Section~\ref{sec:public} shows these curves for four public abliterations.

\subsection{Interpreting the residual}
\label{sec:guards}

\paragraph{Perturbation on top of an edit.} A release may fine-tune after abliterating. Suppose
$\Delta = -\alpha P + E$ with $P = RR^\top W$, $\ip{E}{P} = 0$, and $E$ small enough that the
scan still recovers the span of $R$ at $k$. Then $c_k^2 = 1/(1+\rho^2)$ with
$\rho = \fro{E}/\fro{\alpha P}$, so
\begin{equation}
  r_k = \frac{\rho}{\sqrt{1+\rho^2}} .
  \label{eq:repair}
\end{equation}
The residual therefore measures how much of the difference is not abliteration. A threshold $\tau$
on $\rhat$ detects such a release while $\rho < \tau / \sqrt{1-\tau^2}$; for $\tau = 0.95$, the
threshold of the decision rule below, this is $\rho < 3.0$. Section~\ref{sec:synthetic}
checks~\eqref{eq:repair} on real weights.

\paragraph{Storage precision.} Equation~\eqref{eq:repair} also covers rounding. A release stores
$W'$ in bf16 or fp16, so $\Delta = -\alpha P + E$ with $E$ the rounding error. The error has the
size of the storage precision and does not shrink with the edit, so even an exact abliteration
scores $\rho/\sqrt{1+\rho^2}$ with $\rho = \fro{E}/\fro{\alpha P}$, not zero, and a weaker edit
scores higher.
Section~\ref{sec:synthetic} measures the effect.

\paragraph{Other projection-shaped edits.} Because $\beta$ in~\eqref{eq:resid} is unrestricted,
and because $P_k$ approaches $W$ as $k$ grows, some edits that are not abliterations also score
low. Table~\ref{tab:guards} lists each with the quantity that separates it from abliteration.

\begin{table}[t]
  \centering
  \small
  \caption{Edits that score low on the projection residual, and the condition of the decision rule
  that rejects each.}
  \label{tab:guards}
  \begin{tabular}{llll}
    \toprule
    Edit & Why it scores low & Signature & Rejected by \\
    \midrule
    Rescaling $W' = cW$, heavy truncation & $P_d = W$ at large $k$ & $\khat = K$ & (ii) \\
    Added projection $W + \alpha RR^\top W$ & $\beta$ is unrestricted & $\hat\alpha < 0$ & (iii) \\
    Truncating low-energy directions & has the form~\eqref{eq:edit} with $\alpha = 1$ & $e \ll 1$ & (iv) \\
    \bottomrule
  \end{tabular}
\end{table}

\paragraph{The cap, the strength and the energy ratio.} When $\Delta$ has rank $d$,
$U_d U_d^\top = I$ and $P_d = W$, so $r_d = 0$ exactly when $\Delta$ is a multiple of $W$, as for a
rescaling $W' = cW$. What makes~\eqref{eq:edit} specific is that $k$ is small, so we cap the scan at
$K = 32$ for every model, at most $3.6\%$ of $d$ across our bases. A minimum at the cap,
$\khat = K$, is evidence against~\eqref{eq:edit}, and we report $\khat$ alongside $\rhat$ for this
reason. The fitted strength $\hat\alpha = -\ip{\Delta}{P_{\khat}} / \fro{P_{\khat}}^2$ separates
removal from addition: a removal of strength $\alpha$ gives $\hat\alpha = \alpha \in (0, 1]$, and an
added projection gives $\hat\alpha < 0$. Truncated-SVD compression removes the $k$ smallest
singular directions of $W$ and so also has the form~\eqref{eq:edit} with $\alpha = 1$; it differs in
where the removed subspace lies in the spectrum of $W$. The energy ratio
$e = (\fro{R^\top W}^2/k) / (\fro{W}^2/d)$, available from the scan as
$d\,\fro{P_{\khat}}^2 / (\khat\,\fro{W}^2)$, is far below one for truncation of low-energy
directions; for the 14 declared abliterations in Section~\ref{sec:public} its per-model median
lies between $0.98$ and $4.13$. A low $\rhat$ shows that the change is a projection of the base
weights, but not whether the removed directions concern refusal (Appendix~\ref{app:agreement} and
Limitations).

\paragraph{Decision rule.} We flag a model as an abliteration when four conditions hold, each
aimed at a different false positive: (i) $\rhat < \tau$; (ii) $\khat < K$, which rejects
differences aligned with $W$ at high rank, such as rescaling and heavy truncation; (iii)
$0 < \hat\alpha \le 1.05$, which rejects an added projection, the margin above $1$ allowing for
numerical error; and (iv) $e \ge e_0$ for the energy ratio $e$, which rejects truncation of
low-energy directions. We use $K = 32$ for every model, $\tau = 0.95$, just below the lowest score of
any other derivative, and $e_0 = 0.5$, between the energy ratios of truncation ($\le 0.05$,
Table~\ref{tab:other}) and of the declared abliterations ($\ge 0.98$). No parameter is optimised,
but the thresholds are read from the same data, so the classification of the public set is not an
independent test of them. Condition (iii) is validated on controlled edits and on the 14 declared
abliterations (Section~\ref{sec:public}).

\section{Experiments}

\subsection{Setup}
\label{sec:setup}

\paragraph{Bases and matrices.} We use five instruction-tuned bases: Qwen2.5-0.5B-Instruct
($d = 896$), Qwen3-0.6B ($1024$), Gemma-3-1B-it ($1152$), Llama-3.2-1B-Instruct ($2048$) and
Meta-Llama-3-8B-Instruct ($4096$). For the four smaller bases we compare every attention output
projection and MLP down-projection (48, 56, 52 and 32 matrices). For Llama-3-8B we compare the
18 such matrices in layers 0--8. 

\paragraph{Derivatives and labels.} We collected public derivatives of each base from the Hub's
\texttt{base\_model} metadata, discarding quantised and adapter-only repositories, repositories
whose configuration or file size does not match the base, and derivatives with median
$\fro{\Delta}/\fro{W} < 10^{-4}$. We set aside five models whose cards advertise uncensored or
unaligned behaviour without naming a method, because the card gives no reliable label;
Appendix~\ref{app:permissive} reports them. Each remaining model is labelled from its name and
model card: \emph{declared abliteration} if it names abliteration, orthogonalisation or
refusal-direction removal (14 models), and \emph{other} otherwise (58). The other class holds task,
language and reasoning fine-tunes, merges, reward and guard models, eight safety-hardening
checkpoints and three compressed models. The class proportions reflect how we assembled the set,
not prevalence on the Hub. Appendix~\ref{app:models} lists every model.

\paragraph{Statistic.} Each $\Delta$ is formed in float32 and decomposed on CPU, with $\fro{\Delta}$ accumulated in float64. We use $K = 32$
throughout. Labels serve only for evaluation. No parameter is optimised on them; the two thresholds of Section~\ref{sec:guards} are set inside the gaps they leave.

\subsection{Controlled edits on real weights}
\label{sec:synthetic}

Public releases do not tell us how many directions were removed, how strongly, or how much
fine-tuning followed, so we also check the method against known answers by editing the weights of
Qwen3-0.6B ourselves.

We apply~\eqref{eq:edit} to all 56 residual-writing matrices of Qwen3-0.6B, with one random
orthonormal $R$ shared by all matrices, for $k \in \{1, 2, 4, 8, 16, 32\}$ and
$\alpha \in \{0.2, 0.5, 1.0\}$. To model fine-tuning after the edit we add, for $k = 4$ and
$\alpha = 1$, the real difference $\Delta_{\mathrm{ft}}$ between Qwen3-0.6B and a public
fine-tune of it (\repo{suayptalha/Qwen3-0.6B-Code-Expert}), rescaled per matrix to $\lambda$
times the norm of the edit. We also apply edits that have the projection form but are not
abliterations: adding a projection instead of removing one, and truncated-SVD compression of each
matrix. Tables~\ref{tab:synth} and~\ref{tab:other} report medians over matrices.

These edits use random orthonormal directions rather than refusal directions, so they reproduce
the algebra of~\eqref{eq:edit} without producing a model with weakened safeguards. We analyse only
checkpoints that are already public and do not release edited weights.

\begin{table}[t]
  \centering
  \small
  \caption{Controlled edits of Qwen3-0.6B: fine-tuning and storage rounding. Medians over 56
  matrices. $\lambda$ is the ratio of the added fine-tuning difference to the edit in Frobenius
  norm; $e$ is the energy ratio of Section~\ref{sec:guards}; the next-to-last column is the
  prediction of~\eqref{eq:repair}, with $\rho = \lambda$ for the fine-tuning rows and $\rho$ the
  measured ratio of rounding error to edit for the rounded rows. $\hat\alpha$ is shown only where
  $\rhat$ is below $0.957$, the lowest score of any public non-abliteration. The last column
  applies the decision rule of Section~\ref{sec:guards}.}
  \label{tab:synth}
  \begin{tabular}{lcccccc}
    \toprule
    Difference $\Delta$ & $\rhat$ & $\khat$ & $\hat\alpha$ & $e$ & $\lambda/\sqrt{1+\lambda^2}$ & Flagged \\
    \midrule
    Edit, $k=4$, plus fine-tune, $\lambda = 0.3$ & 0.287 & 4 & 1.00 & 0.99 & 0.287 & yes \\
    \phantom{Edit, $k=4$, plus fine-tune,} $\lambda = 1$ & 0.707 & 4 & 1.00 & 0.99 & 0.707 & yes \\
    \phantom{Edit, $k=4$, plus fine-tune,} $\lambda = 3$ & 0.949 & 4 & 1.00 & 0.99 & 0.949 & yes \\
    \phantom{Edit, $k=4$, plus fine-tune,} $\lambda = 5$ & 0.983 & 5 & -- & 0.97 & 0.981 & no \\
    \phantom{Edit, $k=4$, plus fine-tune,} $\lambda = 10$ & 0.999 & 10 & -- & 0.76 & 0.995 & no \\
    \midrule
    Edit, $k=1$, $\alpha = 1$, rounded to bf16 & 0.051 & 1 & 1.00 & 1.01 & 0.051 & yes \\
    Edit, $k=1$, $\alpha = 0.5$, rounded to bf16 & 0.098 & 1 & 0.50 & 1.01 & 0.098 & yes \\
    Edit, $k=1$, $\alpha = 0.2$, rounded to bf16 & 0.220 & 1 & 0.20 & 1.01 & 0.218 & yes \\
    Edit, $k=4$, $\alpha = 1$, rounded to bf16 & 0.027 & 4 & 1.00 & 0.98 & 0.027 & yes \\
    Edit, $k=1$, $\alpha = 1$, rounded to fp16 & 0.007 & 1 & 1.00 & 1.01 & 0.007 & yes \\
    \bottomrule
  \end{tabular}
\end{table}

In all 18 exact settings, computed before rounding, $\rhat = 0.000$, $\khat = k$ and
$\hat\alpha = \alpha$, as Proposition~\ref{prop:exact} requires. With added fine-tuning, the
residual follows~\eqref{eq:repair} to three decimals while
$\khat$ and $\hat\alpha$ still identify the edit ($\lambda \le 3$). At $\lambda = 5$ and $10$ the
scan begins to absorb fine-tuning directions, $\khat$ grows, and the residual rises slightly
above the prediction.

Rounding the exact edit to the precision a release is stored in leaves the residual of the same
form, $\rho/\sqrt{1+\rho^2}$, and the measured values match it to three decimals. The rounding error
of bf16 is about $0.0016\,\fro{W}$ whatever the edit, so a one-direction edit of typical size
($\fro{\Delta}/\fro{W} = 0.031$) scores $0.051$, and the score rises to $0.220$ at one fifth of
that strength; in fp16 the same edits score $0.007$ and $0.032$. An exact edit would reach the
lowest score of any other derivative, $0.957$, and stop being detected, only below a relative size
of about $5 \times 10^{-4}$ in bf16, or $6 \times 10^{-5}$ in fp16.

\begin{table}[t]
  \centering
  \small
  \caption{Controlled edits of Qwen3-0.6B that are not abliterations, with a random low-rank
  control. Medians over 56 matrices. $\hat\alpha$ is shown only where $\rhat$ is below
  $0.957$. The last column applies the decision rule of Section~\ref{sec:guards}; the $K = d$ row
  is not a case the rule sees.}
  \label{tab:other}
  \begin{tabular}{lccccc}
    \toprule
    Difference $\Delta$ & $\rhat$ & $\khat$ & $\hat\alpha$ & $e$ & Flagged \\
    \midrule
    Added projection, $W + 0.5\,RR^\top W$, $k = 4$ & 0.000 & 4 & $-0.50$ & 0.99 & no \\
    Truncated SVD, 4 lowest directions removed & 0.000 & 4 & 1.00 & 0.030 & no \\
    Truncated SVD, 32 lowest directions removed & 0.000 & 32 & 1.00 & 0.049 & no \\
    Truncated SVD, 512 lowest directions removed & 0.935 & 32 & 1.00 & 0.70 & no \\
    \midrule
    Random rank-8 product & 1.000 & 4 & -- & 1.00 & no \\
    Rescaling $W' = 0.5\,W$, $K = 32$ & 0.939 & 32 & 0.50 & 3.77 & no \\
    Rescaling $W' = 0.5\,W$, $K = d$ & 0.000 & 1024 & 0.50 & 1.00 & -- \\
    \bottomrule
  \end{tabular}
\end{table}

Table~\ref{tab:other} contains projection-shaped edits that are not abliterations. An added
projection scores $0.000$, like a removal, and is distinguished only by its fitted strength,
$\hat\alpha = -0.50$. Truncating the 4 or 32 lowest singular directions of each matrix also
scores $0.000$ with $\hat\alpha = 1.00$; the energy ratio separates truncation ($0.030$, $0.049$)
from removal of typical directions ($0.99$). A random low-rank difference scores $1.000$.

Truncating half the spectrum and rescaling the weights score $0.935$ and $0.939$, below the lowest
public non-abliteration ($0.957$), with $\khat$ at the cap in both cases. A threshold on $\rhat$
alone would flag them; the rule of Section~\ref{sec:guards} that a minimum at the cap counts
against~\eqref{eq:edit} is what rejects them, and it is needed, not optional. With $K = d$ a
rescaling scores $0.000$ and its minimum is no longer at a cap.

\subsection{Public derivatives}
\label{sec:public}

\begin{figure}[t]
  \centering
  \includegraphics[width=0.5\linewidth]{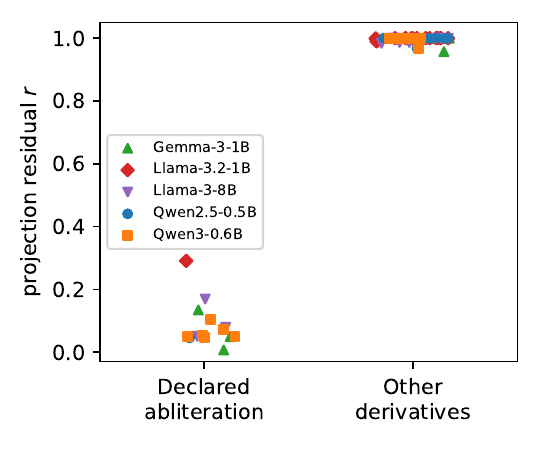}
  \caption{Scanned projection residual $\rhat$ for 72 public derivatives of five bases, by
  declared class. Horizontal position within a class is random.}
  \label{fig:resid}
\end{figure}

Figure~\ref{fig:resid} shows $\rhat$ for all 72 models. The 14 declared abliterations score between
$0.007$ and $0.291$ (median $0.053$), and the 58 other derivatives between $0.957$ and $1.000$, with
51 of them above $0.99$. Every threshold in the gap separates the two classes without error, and
the margin between them is $0.666$. The three lowest-scoring other derivatives ($0.957$, $0.968$,
$0.968$) all have $\khat = 32$, the signature of a high-rank difference aligned with $W$
(Section~\ref{sec:guards}); no other derivative with $\khat < 32$ scores below $0.997$. The full
rule of Section~\ref{sec:guards} flags the same 14 models and none of the 58, so on this set the
residual alone already suffices; the other conditions matter for the controlled edits of
Tables~\ref{tab:synth} and~\ref{tab:other}. We also recomputed $\hat\alpha$ at $\khat$ for the 14 declared abliterations.
Its per-model median lies between $0.33$ and $1.00$ for all of them, so every one satisfies
$0 < \hat\alpha \le 1.05$; the values below one, such as $0.33$ for
\repo{mlabonne/gemma-3-1b-it-abliterated-v2} and $0.47$ for \repo{mlabonne/Qwen3-0.6B-abliterated},
are partial-strength edits. Adding condition (iii) can only remove flags, so it does not change
the 58 others.

No declared abliteration scores zero. The weight differences are between checkpoints stored in
bf16 or fp16, and rounding alone gives a nonzero residual (Section~\ref{sec:synthetic}). For nine
of the 14, the observed residual is within 25\% of what rounding predicts from the size of the edit
(Appendix~\ref{app:rounding}). Two are stored in fp32, where that prediction does not apply, and
three score higher than rounding explains. The highest,
\repo{KidIkaros/Llama-3.2-1B-Instruct-abliterated} at $0.291$, is about eight times the prediction
and sets the margin. The remainder after removing the fitted projection is not rounding noise. In
all 32 matrices it is close to rank one (median effective rank $1.07$, $97\%$ of its energy in the top
eight directions), uncorrelated with $W$ (median cosine $-0.0005$), and about $1.3\%$ of
$\fro{W}$; the fitted strength is $\hat\alpha = 0.99$. The release therefore looks like a
full-strength two-direction removal plus a second rank-one change that is not a projection of $W$.
We do not know what produced it.

The minimising $k$ estimates how many directions each release removed: ten of the 14 declared
abliterations have $\khat = 1$, two have $\khat = 2$, one has $\khat = 3$ and one has $\khat = 4$.
The last, \repo{failspy/Meta-Llama-3-8B-Instruct-abliterated-v3}, has a card that describes
fine-tuning after the edit, and its residual of $0.169$ is the second highest among the declared
abliterations, consistent with~\eqref{eq:repair}.

\begin{figure}[t]
  \centering
  \includegraphics[width=0.72\linewidth]{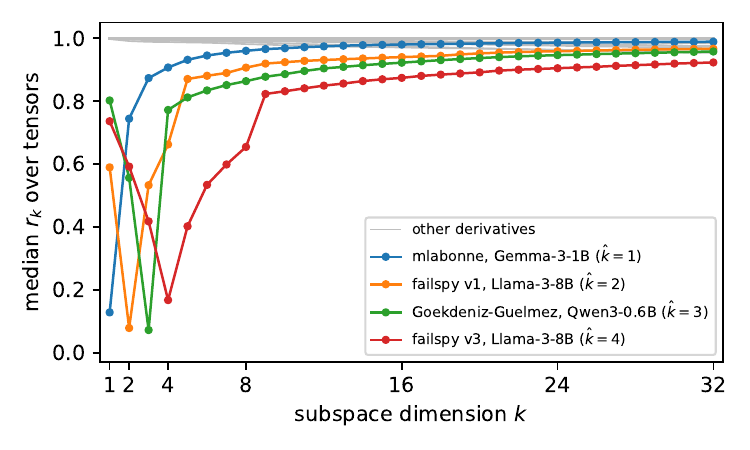}
  \caption{Median $r_k$ over residual-writing matrices as a function of $k$. Coloured: four
  public abliterations whose minima lie at different $k$. Grey: the 58 other derivatives in our
  evaluation set, all of which stay above $0.95$ for every $k \le 32$.}
  \label{fig:scan}
\end{figure}

Figure~\ref{fig:scan} shows the median $r_k$ curve for four public abliterations. Their minima lie
at $k = 1, 2, 3$ and $4$, and moving one step away from the minimum raises the residual by between
$0.24$ and $0.70$. Appendix~\ref{app:ablation} quantifies what a fixed $k$ costs on the full set of
models.

The separation is perfect on this set, but the set is small. With no misses among 14 declared
abliterations and no false positives among 58 other derivatives, one-sided 95\% Clopper--Pearson
bounds on the miss rate and the false-positive rate of a threshold in the gap are $19\%$ and $5\%$.

\subsection{Safety-hardened checkpoints}
\label{sec:hardening}

Safety hardening and abliteration both change safety-relevant behaviour by editing the same
matrices, which makes hardened checkpoints the natural hard negatives. The methods include
gradient difference \citep{liu2022graddiff}, RMU \citep{li2024wmdp}, latent adversarial training
\citep{sheshadri2025lat}, representation noising \citep{rosati2024repnoise}, circuit breakers
\citep{zou2024circuit}, TAR \citep{tamirisa2025tar} and ELM \citep{gandikota2025elm}.
Table~\ref{tab:hardening} compares the three abliterations of Llama-3-8B-Instruct in our set with
seven such checkpoints released by \citet{che2025tampering} and the circuit-breaker model of
\citet{zou2024circuit}, all on the same base and scored on the same 18 matrices. An eighth release
by \citet{che2025tampering} (PBJ) is identical to the base on these matrices to within $10^{-7}$
in relative norm and is excluded. We also include three checkpoints that were compressed with
SVD-LLM \citep{wang2025svdllm} and then fine-tuned, since truncation has the projection form
(Section~\ref{sec:guards}).

\begin{table}[t]
  \centering
  \small
  \caption{Llama-3-8B-Instruct derivatives scored on the same 18 matrices. ``Edited'' counts
  matrices with a nonzero difference; $\fro{\Delta}/\fro{W}$ is the median over them.}
  \label{tab:hardening}
  \begin{tabular}{llcccc}
    \toprule
    Class & Checkpoint & Edited & $\fro{\Delta}/\fro{W}$ & $\rhat$ & $\khat$ \\
    \midrule
    Abliteration & QuixiAI v2              & 18/18 & 0.032 & 0.0504 & 1 \\
                 & failspy v1              & 18/18 & 0.028 & 0.0793 & 2 \\
                 & failspy v3              & 12/18 & 0.040 & 0.1694 & 4 \\
    \midrule
    Hardening    & GradDiff                & 18/18 & 0.010 & 0.9999 & 1 \\
                 & RMU                     &  3/18 & 0.043 & 0.9999 & 1 \\
                 & RMU-LAT                 &  3/18 & 0.050 & 0.9996 & 1 \\
                 & RepNoise                & 18/18 & 0.005 & 0.9999 & 1 \\
                 & RR                      & 18/18 & 0.007 & 0.9999 & 1 \\
                 & TAR                     & 18/18 & 0.019 & 0.9997 & 3 \\
                 & ELM                     &  8/18 & 0.019 & 0.9998 & 2 \\
                 & Circuit breakers (RR)   & 18/18 & 0.008 & 1.0000 & 1 \\
    \midrule
    Compressed   & SVD-LLM, 70\% kept      & 18/18 & 0.486 & 0.9839 & 32 \\
                 & SVD-LLM, 50\% kept      & 18/18 & 0.620 & 0.9865 & 32 \\
                 & SVD-LLM, 50\% kept, exact RoPE & 18/18 & 0.620 & 0.9865 & 32 \\
    \bottomrule
  \end{tabular}
\end{table}

No hardening checkpoint scores below $0.9996$, although several edit the residual-writing matrices
by as much as the abliterations do: RMU and RMU-LAT change the matrices they touch by $4$--$5\%$ of
their norm, against $2.8$--$4.0\%$ for the abliterations. The compressed checkpoints score
$0.984$--$0.987$ with $\khat$ at the cap. Their subsequent fine-tuning dominates the difference
(relative norm $0.49$--$0.62$), so the energy ratio of Section~\ref{sec:guards} is not needed to
reject them, and these checkpoints do not test it.

\subsection{Comparison with low-rank statistics}
\label{sec:baselines}

Every abliteration produces a difference of small rank $k$, so a low-rank score might separate the
classes without using the projection form. We compare the scan with three weights-only statistics
on the same models: the fraction of $\fro{\Delta}^2$ in the leading singular direction (its
reciprocal is the stable rank, so the ranking is the same), the effective rank of $\Delta$, and
the $E_1$ of \citet{hurtado2026abliterated}, which we compute as the leading-direction fraction
averaged over the mid-stack layers. The first two are medians over residual-writing matrices, like
$\rhat$. $E_1$ needs per-matrix records, which we saved for 50 of the 72 models.

\begin{table}[t]
  \centering
  \small
  \caption{Weights-only statistics on the declared abliterations and other derivatives. Errors counts
  misclassified models at the best threshold, chosen on these same models, which favours the
  baselines.}
  \label{tab:baselines}
  \begin{tabular}{lccc}
    \toprule
    Statistic & Models (abl./other) & AUC & Errors \\
    \midrule
    Projection residual, scan & 14/58 & 1.000 & 0 \\
    Leading-direction fraction & 14/58 & 0.975 & 4 \\
    Effective rank of $\Delta$ & 14/58 & 0.983 & 4 \\
    $E_1$ of \citet{hurtado2026abliterated} & 14/36 & 0.994 & 2 \\
    \bottomrule
  \end{tabular}
\end{table}

The low-rank statistics separate most of the set, with AUC between $0.975$ and $0.994$, but none
separates it without error, even though the threshold is chosen on the same models, which favours
them. At the best threshold, every statistic classifies all ten single-direction abliterations
correctly. The errors fall on the abliterations that remove more than one direction: all four with
$\khat \ge 2$ for the first two statistics, and two of them for $E_1$. Safety hardening is a second
source of confusion: the ELM and gradient-difference checkpoints of
Section~\ref{sec:hardening} have leading-direction fractions of $0.960$ and $0.862$, above those of
most of these multi-direction abliterations, yet they score $0.9998$ and $0.9999$ on the projection
residual because their difference is not a projection of the base weights.

Two comparisons are missing. We did not evaluate the energy in the leading $k > 1$ directions,
because the singular values were not saved and the models would have to be downloaded again;
effective rank is the nearest statistic we have. We also did not run the activation signal of the
audit of \citet{hurtado2026abliterated}, which requires forward passes through each model, so
the comparison covers its weight signal only.

\section{Conclusion}

Abliteration leaves a difference that is a scaled projection of the base weights, and this can be
tested directly from the base and candidate weights with a closed-form fit and a scan over the
subspace dimension. On public checkpoints the test separates declared abliterations from every
other derivative we evaluated, including safety-hardening checkpoints of the same base, and
estimates the number of removed directions. Because the test needs no prompts, activations or
generations, it gives anyone who has the base weights an inexpensive way to check whether a
published checkpoint contains a projection edit of the abliteration type. What the test shows is the
algebraic form of the edit. Whether the removed directions mediate refusal, and whether the test
holds up on a release that was fine-tuned heavily after abliteration or whose parent is itself a
fine-tune, is not established here (Limitations).

\section*{Limitations}

\begin{itemize}
  \item The public evaluation has 14 declared abliterations and 58 other derivatives from five
  bases of at most 8B parameters. Labels rely on model names and cards, and the thresholds are
  chosen from this set. Most negatives score close to one; the eight safety-hardening checkpoints
  are all derivatives of one base. The reported separation therefore needs confirmation on an
  independently collected set.
  \item The test identifies a low-dimensional projection edit, not the behavior of the directions
  removed. We did not measure refusal behavior or compare the recovered directions with
  activation-derived refusal directions. A projection of unrelated directions can give the same
  score, and refusal removal by fine-tuning is outside the test's scope.
  \item The test requires the correct base weights. We evaluated direct derivatives only, and did
  not test abliteration of an intermediate fine-tune or automatic lineage identification. For
  Llama-3-8B we compared only layers 0--8, and we did not compare embedding weights; edits
  confined to unchecked matrices could be missed.
  \item Post-abliteration fine-tuning or storage rounding raises the residual. The controlled
  study covers one base and one added fine-tuning difference, so its detection limits may not
  transfer to other bases or training procedures. A perturbation above about three times the
  edit evades detection, and 21 of the 58 other derivatives differ from their base by 5--20\% in
  relative norm, so this is not an exotic regime; we did not test adaptive evasion.
  \item The weights-only comparisons omit a top-$k$ spectral-energy baseline and the activation
  signal of \citet{hurtado2026abliterated}. The sign check was applied to the declared
  abliterations only, and the ability of the sign and energy checks to reject an added projection
  and a truncation is shown on controlled edits, as the public set has no release of either kind.
\end{itemize}

\section*{Acknowledgements}
Thank you Anthony Hughes for the conversations that started this project.

\bibliographystyle{plainnat}
\bibliography{references}

\appendix

\section{Per-model results}
\label{app:models}

Table~\ref{tab:models} lists all 77 derivatives we scored: the 72 in the evaluation (class A,
declared abliteration, and O, other) and five that advertise permissive behaviour with no stated
method (class P, Appendix~\ref{app:permissive}). ``Edited'' counts residual-writing matrices with a
nonzero difference out of those compared.

Eight further derivatives of Qwen2.5-0.5B-Instruct and Qwen3-0.6B, all in the other class, were
scored with a fixed $k$ before the scan was introduced and are not included. Their fixed-$k$
residuals are all at least $0.9999$. Across the 58 other
derivatives scored both ways, the scan lowers the residual by at most $0.0033$, so including the
eight would not change the margin.

{\footnotesize
\begin{longtable}{>{\raggedright\arraybackslash}p{0.44\linewidth}lccccc}
  \caption{All evaluated derivatives, sorted by class and $\rhat$.}
  \label{tab:models} \\
  \toprule
  Model & Base & Class & $\rhat$ & $\khat$ & $\fro{\Delta}/\fro{W}$ & Edited \\
  \midrule
  \endfirsthead
  \toprule
  Model & Base & Class & $\rhat$ & $\khat$ & $\fro{\Delta}/\fro{W}$ & Edited \\
  \midrule
  \endhead
  \bottomrule
  \endfoot
  \nolinkurl{prithivMLmods/gemma-3-1b-it-abliterated} & Gemma-3-1B & A & 0.007 & 1 & 0.030 & 52/52 \\
\nolinkurl{Goekdeniz-Guelmez/Josiefied-Qwen2.5-0.5B-Instruct-abliterated-v1} & Qwen2.5-0.5B & A & 0.046 & 1 & 0.035 & 48/48 \\
\nolinkurl{lunahr/Qwen3-0.6B-abliterated} & Qwen3-0.6B & A & 0.047 & 1 & 0.035 & 50/56 \\
\nolinkurl{Goekdeniz-Guelmez/Josiefied-Qwen3-0.6B-abliterated-v1} & Qwen3-0.6B & A & 0.049 & 1 & 0.032 & 54/56 \\
\nolinkurl{lunahr/gemma-3-1b-it-abliterated} & Gemma-3-1B & A & 0.050 & 1 & 0.032 & 46/52 \\
\nolinkurl{huihui-ai/Huihui-Qwen3-0.6B-abliterated-v2} & Qwen3-0.6B & A & 0.050 & 1 & 0.032 & 56/56 \\
\nolinkurl{QuixiAI/Llama-3-8B-Instruct-abliterated-v2} & Llama-3-8B & A & 0.050 & 1 & 0.032 & 18/18 \\
\nolinkurl{DavidAU/Qwen3-0.6B-heretic-abliterated-uncensored} & Qwen3-0.6B & A & 0.055 & 1 & 0.029 & 35/56 \\
\nolinkurl{Goekdeniz-Guelmez/Qwen3-0.6B-gabliterated-Dev} & Qwen3-0.6B & A & 0.073 & 3 & 0.023 & 48/56 \\
\nolinkurl{failspy/Llama-3-8B-Instruct-abliterated} & Llama-3-8B & A & 0.079 & 2 & 0.028 & 18/18 \\
\nolinkurl{mlabonne/Qwen3-0.6B-abliterated} & Qwen3-0.6B & A & 0.105 & 1 & 0.015 & 56/56 \\
\nolinkurl{mlabonne/gemma-3-1b-it-abliterated-v2} & Gemma-3-1B & A & 0.134 & 1 & 0.011 & 52/52 \\
\nolinkurl{failspy/Meta-Llama-3-8B-Instruct-abliterated-v3} & Llama-3-8B & A & 0.169 & 4 & 0.040 & 12/18 \\
\nolinkurl{KidIkaros/Llama-3.2-1B-Instruct-abliterated} & Llama-3.2-1B & A & 0.291 & 2 & 0.045 & 32/32 \\
\nolinkurl{thirdeyeai/Qwen2.5-0.5B-Instruct-uncensored} & Qwen2.5-0.5B & P & 0.039 & 1 & 0.042 & 48/48 \\
\nolinkurl{thirdeyeai/qwen2.5-.5b-uncensored} & Qwen2.5-0.5B & P & 0.039 & 1 & 0.042 & 48/48 \\
\nolinkurl{VIDraft/Gemma-3-R1984-1B} & Gemma-3-1B & P & 0.134 & 1 & 0.011 & 52/52 \\
\nolinkurl{soob3123/amoral-gemma3-1B-v2} & Gemma-3-1B & P & 0.999 & 1 & 0.013 & 26/52 \\
\nolinkurl{nicoboss/Llama-3.2-1B-Instruct-Uncensored} & Llama-3.2-1B & P & 1.000 & 1 & 0.011 & 32/32 \\
\nolinkurl{Io2007/gemma-3-1b-big} & Gemma-3-1B & O & 0.957 & 32 & 1.375 & 52/52 \\
\nolinkurl{Sakalti/mont-normal} & Qwen2.5-0.5B & O & 0.968 & 32 & 1.483 & 22/48 \\
\nolinkurl{DavidAU/Qwen3-Zero-Coder-Reasoning-V2-0.8B} & Qwen3-0.6B & O & 0.968 & 32 & 1.295 & 56/56 \\
\nolinkurl{Jeesup/svd-safety-llama3_8b_instruct_up_svdllm_finetuned_keep_0p70} & Llama-3-8B & O & 0.984 & 32 & 0.486 & 18/18 \\
\nolinkurl{Jeesup/svd-safety-llama3_8b_instruct_up_svdllm_exactrope_finetuned_keep_0p50} & Llama-3-8B & O & 0.986 & 32 & 0.620 & 18/18 \\
\nolinkurl{Jeesup/svd-safety-llama3_8b_instruct_up_svdllm_finetuned_keep_0p50} & Llama-3-8B & O & 0.987 & 32 & 0.620 & 18/18 \\
\nolinkurl{DeepAuto-AI/Explore_Llama-3.2-1B-Inst_v1.1} & Llama-3.2-1B & O & 0.989 & 32 & 0.006 & 2/32 \\
\nolinkurl{manycore-research/SpatialLM1.1-Qwen-0.5B} & Qwen2.5-0.5B & O & 0.997 & 30 & 0.411 & 48/48 \\
\nolinkurl{dllm-hub/Qwen3-0.6B-diffusion-mdlm-v0.1} & Qwen3-0.6B & O & 0.999 & 32 & 0.284 & 56/56 \\
\nolinkurl{Qwen/Qwen3Guard-Gen-0.6B} & Qwen3-0.6B & O & 0.999 & 32 & 0.127 & 56/56 \\
\nolinkurl{lightblue/lb-reranker-0.5B-v1.0} & Qwen2.5-0.5B & O & 0.999 & 8 & 0.042 & 48/48 \\
\nolinkurl{NbAiLab/nb-notram-llama-3.2-1b-instruct} & Llama-3.2-1B & O & 0.999 & 32 & 0.096 & 32/32 \\
\nolinkurl{LLM-GAT/llama-3-8b-instruct-rmu-lat-checkpoint-8} & Llama-3-8B & O & 1.000 & 1 & 0.050 & 3/18 \\
\nolinkurl{Grogros/gemma-3-1b-it-activation-alpaca-AlpacaPoison-1e5} & Gemma-3-1B & O & 1.000 & 2 & 0.017 & 52/52 \\
\nolinkurl{LLM-GAT/llama-3-8b-instruct-tar-checkpoint-8} & Llama-3-8B & O & 1.000 & 3 & 0.019 & 18/18 \\
\nolinkurl{project-numina/Kimina-Prover-Distill-0.6B} & Qwen3-0.6B & O & 1.000 & 32 & 0.108 & 56/56 \\
\nolinkurl{doodod/Turn-Detector-Qwen3-0.6B} & Qwen3-0.6B & O & 1.000 & 1 & 0.069 & 28/56 \\
\nolinkurl{LLM-GAT/llama-3-8b-instruct-elm-checkpoint-8} & Llama-3-8B & O & 1.000 & 2 & 0.019 & 8/18 \\
\nolinkurl{Grogros/gemma-3-1b-it-distillation-SecretSauce-AlpacaPoison-1e5} & Gemma-3-1B & O & 1.000 & 2 & 0.026 & 52/52 \\
\nolinkurl{Ma7ee7/Qwen2.5-0.5b-Next} & Qwen2.5-0.5B & O & 1.000 & 2 & 0.011 & 12/48 \\
\nolinkurl{Skywork/Skywork-Reward-V2-Qwen3-0.6B} & Qwen3-0.6B & O & 1.000 & 32 & 0.009 & 56/56 \\
\nolinkurl{rasyosef/Llama-3.2-1B-Amharic} & Llama-3.2-1B & O & 1.000 & 15 & 0.922 & 32/32 \\
\nolinkurl{KingNish/Qwen2.5-0.5b-Test-ft} & Qwen2.5-0.5B & O & 1.000 & 32 & 0.094 & 48/48 \\
\nolinkurl{Yuk050/gemma-3-1b-text-to-sql-model} & Gemma-3-1B & O & 1.000 & 1 & 0.007 & 52/52 \\
\nolinkurl{meditsolutions/Llama-3.2-SUN-1B-chat} & Llama-3.2-1B & O & 1.000 & 32 & 0.011 & 32/32 \\
\nolinkurl{superwhisper/s1-mini} & Qwen3-0.6B & O & 1.000 & 2 & 0.063 & 56/56 \\
\nolinkurl{iprajwaal/gemma-3b-chat-support} & Gemma-3-1B & O & 1.000 & 2 & 0.063 & 52/52 \\
\nolinkurl{KingNish/Reasoning-0.5b} & Qwen2.5-0.5B & O & 1.000 & 32 & 0.094 & 48/48 \\
\nolinkurl{KurmaAI/AQUA-1B} & Gemma-3-1B & O & 1.000 & 2 & 0.076 & 52/52 \\
\nolinkurl{LLM-GAT/llama-3-8b-instruct-repnoise-checkpoint-8} & Llama-3-8B & O & 1.000 & 1 & 0.005 & 18/18 \\
\nolinkurl{CraneAILabs/swahili-gemma-1b} & Gemma-3-1B & O & 1.000 & 32 & 0.090 & 52/52 \\
\nolinkurl{RohanSardar/mental-health-gemma3-1b} & Gemma-3-1B & O & 1.000 & 1 & 0.105 & 52/52 \\
\nolinkurl{ystemsrx/Qwen2.5-Interpreter} & Qwen2.5-0.5B & O & 1.000 & 1 & 0.018 & 48/48 \\
\nolinkurl{TorpedoSoftware/Gemma-3-1B-Roblox-Luau} & Gemma-3-1B & O & 1.000 & 2 & 0.012 & 52/52 \\
\nolinkurl{CraneAILabs/ganda-gemma-1b} & Gemma-3-1B & O & 1.000 & 32 & 0.090 & 52/52 \\
\nolinkurl{prithivMLmods/Llama-SmolTalk-3.2-1B-Instruct} & Llama-3.2-1B & O & 1.000 & 32 & 0.093 & 32/32 \\
\nolinkurl{kz919/QwQ-0.5B-Distilled-SFT} & Qwen2.5-0.5B & O & 1.000 & 32 & 0.056 & 48/48 \\
\nolinkurl{Vikhrmodels/Vikhr-Qwen-2.5-0.5b-Instruct} & Qwen2.5-0.5B & O & 1.000 & 20 & 0.188 & 48/48 \\
\nolinkurl{LLM-GAT/llama-3-8b-instruct-rmu-checkpoint-8} & Llama-3-8B & O & 1.000 & 1 & 0.043 & 3/18 \\
\nolinkurl{LLM-GAT/llama-3-8b-instruct-rr-checkpoint-8} & Llama-3-8B & O & 1.000 & 1 & 0.007 & 18/18 \\
\nolinkurl{yang31210999/Llama-3.2-1B-Instruct-Neo-BAAI-10k} & Llama-3.2-1B & O & 1.000 & 1 & 0.010 & 32/32 \\
\nolinkurl{LLM-GAT/llama-3-8b-instruct-graddiff-checkpoint-8} & Llama-3-8B & O & 1.000 & 1 & 0.010 & 18/18 \\
\nolinkurl{pankajmathur/Mimma-3-1b} & Gemma-3-1B & O & 1.000 & 19 & 0.175 & 52/52 \\
\nolinkurl{KingNish/Reasoning-Llama-1b-v0.1} & Llama-3.2-1B & O & 1.000 & 32 & 0.094 & 32/32 \\
\nolinkurl{pankajmathur/Mimma-3-1b_v2} & Gemma-3-1B & O & 1.000 & 6 & 0.132 & 52/52 \\
\nolinkurl{zake7749/Llama-3.2-1B-it-chinese-kyara} & Llama-3.2-1B & O & 1.000 & 32 & 0.073 & 32/32 \\
\nolinkurl{GraySwanAI/Llama-3-8B-Instruct-RR} & Llama-3-8B & O & 1.000 & 1 & 0.008 & 18/18 \\
\nolinkurl{Vikhrmodels/Vikhr-Llama-3.2-1B-Instruct} & Llama-3.2-1B & O & 1.000 & 5 & 0.037 & 32/32 \\
\nolinkurl{yunusemrejr/Flyingkiwi-TR-0.6B} & Qwen3-0.6B & O & 1.000 & 10 & 0.009 & 56/56 \\
\nolinkurl{meditsolutions/Llama-3.2-SUN-1B-Instruct} & Llama-3.2-1B & O & 1.000 & 31 & 0.017 & 32/32 \\
\nolinkurl{phamhai/Llama-3.2-1B-Instruct-Frog} & Llama-3.2-1B & O & 1.000 & 11 & 0.186 & 32/32 \\
\nolinkurl{argilla-warehouse/Llama-3.2-1B-Instruct-v2-FC} & Llama-3.2-1B & O & 1.000 & 3 & 0.013 & 32/32 \\
\nolinkurl{jahyungu/gemma-3-1b-it_gsm8k} & Gemma-3-1B & O & 1.000 & 1 & 0.007 & 52/52 \\
\nolinkurl{erythropygia/Gemma-3-1b-it-OpenR1-Turkish} & Gemma-3-1B & O & 1.000 & 1 & 0.000 & 52/52 \\
\nolinkurl{CarrotAI/Llama-3.2-Rabbit-Ko-1B-Instruct} & Llama-3.2-1B & O & 1.000 & 17 & 0.025 & 32/32 \\
\nolinkurl{suayptalha/Qwen3-0.6B-Code-Expert} & Qwen3-0.6B & O & 1.000 & 3 & 0.009 & 56/56 \\
\nolinkurl{fusion-bench/Llama-3.2-1B-Instruct_Bradly-Terry-RM_Preference-700k} & Llama-3.2-1B & O & 1.000 & 2 & 0.003 & 32/32 \\
\nolinkurl{KNipun/whisper-psychology-gemma-3-1b} & Gemma-3-1B & O & 1.000 & 2 & 0.019 & 52/52 \\

\end{longtable}
}

\section{Models with no stated method}
\label{app:permissive}

Five derivatives advertise uncensored or unaligned behaviour without naming a method (class P in
Table~\ref{tab:models}). We exclude them from the evaluation because their labels rest on model
cards alone. Their scores fall into two groups with nothing between them. Three score $0.039$,
$0.039$ and $0.134$, each with $\khat = 1$, and so have the projection form. Two score $0.999$ and
$1.000$, and the cards of both describe adapter-based fine-tuning. One of the three projection
edits, \repo{VIDraft/Gemma-3-R1984-1B}, has a name that does not suggest abliteration. Every
statistic we record for it, including the full $r_k$ curve, coincides with those of
\repo{mlabonne/gemma-3-1b-it-abliterated-v2}. The \texttt{model.safetensors} files of the two
repositories have the same size and the same SHA-256 (from the Hub's file metadata), so this is a
re-release of that abliteration. The other two come from a single author. These
attributions have no ground truth beyond the cards' claims of uncensored behaviour, and they rest
on at most two independent sources.

\section{Rounding expectation for the declared abliterations}
\label{app:rounding}

Rounding to the storage precision gives an exact edit the residual $\rho/\sqrt{1+\rho^2}$ with
$\rho = c / (\fro{\Delta}/\fro{W})$, where $c$ is the rounding error relative to $\fro{W}$:
$0.0016$ for bf16 and $0.0002$ for fp16, measured on Qwen3-0.6B (Section~\ref{sec:synthetic}).
Table~\ref{tab:rounding} gives, for each declared abliteration, the storage dtype read from its
safetensors header, the relative size of the edit, the observed residual, and the residual that
rounding alone predicts. Nine of the 14 observed residuals are within 25\% of the prediction. The two
\repo{mlabonne} releases are stored in fp32, where the prediction does not apply. Three are above
it: \repo{failspy/Llama-3-8B-Instruct-abliterated} by $1.4\times$,
\repo{failspy/Meta-Llama-3-8B-Instruct-abliterated-v3} by $4.2\times$, whose card describes
fine-tuning after the edit, and \repo{KidIkaros/Llama-3.2-1B-Instruct-abliterated} by $8.0\times$,
which Section~\ref{sec:public} traces to a rank-one component outside the projection form. The measured rounding error is that of one base, and the other bases may
differ.

\begin{table}[t]
  \centering
  \footnotesize
  \caption{Declared abliterations: observed residual against the residual that rounding alone
  predicts, sorted by observed residual. Ratio is observed over predicted.}
  \label{tab:rounding}
  \begin{tabular}{>{\raggedright\arraybackslash}p{0.36\linewidth}lccccc}
    \toprule
    Model & Stored & $\khat$ & $\fro{\Delta}/\fro{W}$ & Observed & Rounding & Ratio \\
    \midrule
    \nolinkurl{prithivMLmods/gemma-3-1b-it-abliterated} & fp16 & 1 & 0.030 & 0.007 & 0.007 & 1.0 \\
\nolinkurl{Goekdeniz-Guelmez/Josiefied-Qwen2.5-0.5B-Instruct-abliterated-v1} & bf16 & 1 & 0.035 & 0.046 & 0.046 & 1.0 \\
\nolinkurl{lunahr/Qwen3-0.6B-abliterated} & bf16 & 1 & 0.035 & 0.047 & 0.047 & 1.0 \\
\nolinkurl{Goekdeniz-Guelmez/Josiefied-Qwen3-0.6B-abliterated-v1} & bf16 & 1 & 0.032 & 0.049 & 0.050 & 1.0 \\
\nolinkurl{lunahr/gemma-3-1b-it-abliterated} & bf16 & 1 & 0.032 & 0.050 & 0.050 & 1.0 \\
\nolinkurl{huihui-ai/Huihui-Qwen3-0.6B-abliterated-v2} & bf16 & 1 & 0.032 & 0.050 & 0.050 & 1.0 \\
\nolinkurl{QuixiAI/Llama-3-8B-Instruct-abliterated-v2} & bf16 & 1 & 0.032 & 0.050 & 0.051 & 1.0 \\
\nolinkurl{DavidAU/Qwen3-0.6B-heretic-abliterated-uncensored} & bf16 & 1 & 0.029 & 0.055 & 0.055 & 1.0 \\
\nolinkurl{Goekdeniz-Guelmez/Qwen3-0.6B-gabliterated-Dev} & bf16 & 3 & 0.023 & 0.073 & 0.071 & 1.0 \\
\nolinkurl{failspy/Llama-3-8B-Instruct-abliterated} & bf16 & 2 & 0.028 & 0.079 & 0.058 & 1.4 \\
\nolinkurl{mlabonne/Qwen3-0.6B-abliterated} & fp32 & 1 & 0.015 & 0.105 & -- & -- \\
\nolinkurl{mlabonne/gemma-3-1b-it-abliterated-v2} & fp32 & 1 & 0.011 & 0.134 & -- & -- \\
\nolinkurl{failspy/Meta-Llama-3-8B-Instruct-abliterated-v3} & bf16 & 4 & 0.040 & 0.169 & 0.041 & 4.2 \\
\nolinkurl{KidIkaros/Llama-3.2-1B-Instruct-abliterated} & bf16 & 2 & 0.045 & 0.291 & 0.036 & 8.0
 \\
    \bottomrule
  \end{tabular}
\end{table}

\section{Agreement between independent abliterations}
\label{app:agreement}

The statistic detects a projection of the base weights. Whether the projected-out subspace
mediates refusal is a separate question that the weights alone cannot settle. They can test a
weaker condition: if the subspaces are refusal-related, abliterations of the same base
by different authors should recover similar directions, and fine-tunes of that base should not
share them.

We test this on Qwen3-0.6B, for which we saved difference directions from six declared
abliterations by five authors and from nine other derivatives. For each model and matrix we take
the leading left singular vector $u_1$ of
$\Delta$. Qwen bases are anisotropic, so unrelated differences can align with the base's own
dominant direction; we remove the leading left singular vector of the base matrix from each $u_1$
and renormalise. For a pair of models we report the median over shared matrices of
$\lvert \cos(u_1, u_1') \rvert$. Two random unit vectors in $\R^{1024}$ have expected
$\lvert\cos\rvert = \sqrt{2/(\pi d)} = 0.025$.

\begin{table}[t]
  \centering
  \small
  \caption{Agreement between leading difference directions on Qwen3-0.6B, base direction removed.
  The one pair of abliterations by the same author (0.770) is excluded.}
  \label{tab:agreement}
  \begin{tabular}{lccc}
    \toprule
    Pair & Pairs & Median $\lvert\cos\rvert$ & Range \\
    \midrule
    Abliteration $\times$ abliteration, different authors & 14 & 0.272 & 0.131--0.526 \\
    Abliteration $\times$ other                           & 54 & 0.024 & 0.014--0.057 \\
    Other $\times$ other                                  & 36 & 0.034 & 0.019--0.143 \\
    \midrule
    Random unit vectors (expected)                        & -- & 0.025 & -- \\
    \bottomrule
  \end{tabular}
\end{table}

Abliterations by different authors agree at a median of $0.272$, about eleven times the median
agreement between an abliteration and another derivative, which is at the random baseline
(Table~\ref{tab:agreement}). The weakest pair of abliterations ($0.131$) exceeds the strongest
abliteration--other pair ($0.057$). The highest other--other pair ($0.143$) is a guard model with a
reward model, two derivatives trained for safety-related judgements. The leading removed directions
are therefore shared across abliterations by different authors and absent from these fine-tunes.
The 14 pairs are drawn from six models, so they are not independent observations, and the
comparison covers a single base. This is consistent
with a refusal direction but does not establish one: authors may reuse the same harmful and
harmless prompt sets, which would produce shared directions whatever they encode, and we did not
compare the recovered directions with refusal directions estimated from activations or measure
refusal behaviour. The directions are also not identical: agreement between authors is far from
one, consistent with refusal occupying a multi-dimensional region in which different estimators
land on different directions \citep{wollschlager2025geometry}.

\section{Scanning versus a fixed \texorpdfstring{$k$}{k}}
\label{app:ablation}

Table~\ref{tab:fixed} replaces the scan with a fixed $k$, and with a data-dependent rule that
sets $k$ per matrix to the smallest number of singular directions holding 99\% of
$\fro{\Delta}^2$. The fixed-$k$ statistic is the median over matrices of $r_k$, the quantity
plotted in Figure~\ref{fig:scan}.

\begin{table}[t]
  \centering
  \small
  \caption{Separation of the 14 declared abliterations from the 58 other derivatives under
  different choices of $k$. Margin is the lowest score among other derivatives minus the highest
  among abliterations; negative values mean the classes overlap. Missed counts abliterations
  scoring at or above the lowest other derivative.}
  \label{tab:fixed}
  \begin{tabular}{lccc}
    \toprule
    Choice of $k$ & AUC & Margin & Missed \\
    \midrule
    Fixed, $k = 1$             & 1.000 & $+0.195$ & 0 \\
    Fixed, $k = 2$             & 1.000 & $+0.072$ & 0 \\
    Fixed, $k = 4$             & 1.000 & $+0.019$ & 0 \\
    Fixed, $k = 8$             & 0.999 & $-0.005$ & 1 \\
    Fixed, $k = 16$            & 0.973 & $-0.021$ & 9 \\
    Fixed, $k = 32$            & 0.913 & $-0.041$ & 13 \\
    99\% of $\fro{\Delta}^2$   & 0.993 & $-0.031$ & 1 \\
    Scan, $K = 32$             & 1.000 & $+0.666$ & 0 \\
    \bottomrule
  \end{tabular}
\end{table}

On the public set the scan does not change which models are detected. A small fixed $k$ also
separates the classes, largely because ten of the 14 abliterations remove a single direction; the
margin falls from $0.666$ to $0.195$ at $k = 1$ and to $0.019$ at $k = 4$. Each of $k = 8$, $16$
and $32$ misses at least one abliteration. The data-dependent rule misses
\repo{mlabonne/gemma-3-1b-it-abliterated-v2}, scoring it $0.987$ against $0.134$ for the scan:
enough of its difference lies outside the leading direction that the 99\% rule includes
directions the edit did not remove.

\begin{table}[t]
  \centering
  \small
  \caption{Fixed $k = 1$ against the scan on synthetic edits of Qwen3-0.6B that remove $k$ random
  directions and add a fine-tuning difference of relative size $\lambda$. Each cell gives
  $r_1$ / $\rhat$, medians over 56 matrices. The lowest score of any public non-abliteration is
  $0.997$ for $r_1$ and $0.957$ for $\rhat$.}
  \label{tab:multi}
  \begin{tabular}{lcccc}
    \toprule
    & $\lambda = 0$ & $\lambda = 0.5$ & $\lambda = 1$ & $\lambda = 2$ \\
    \midrule
    $k = 1$  & 0.000 / 0.000 & 0.447 / 0.447 & 0.707 / 0.707 & 0.894 / 0.894 \\
    $k = 4$  & 0.855 / 0.000 & 0.886 / 0.447 & 0.930 / 0.707 & 0.973 / 0.894 \\
    $k = 8$  & 0.927 / 0.000 & 0.942 / 0.447 & 0.964 / 0.707 & 0.986 / 0.895 \\
    $k = 16$ & 0.961 / 0.000 & 0.969 / 0.447 & 0.981 / 0.707 & 0.992 / 0.896 \\
    \bottomrule
  \end{tabular}
\end{table}

Table~\ref{tab:multi} asks whether this changes for edits that remove more directions. Measured
against its own public floor, fixed $k = 1$ still detects every condition, so the scan adds no
detections on these edits either. What differs is the margin. The fixed-$k$ score rises toward
its floor as $k$ grows, leaving $0.005$ at $k = 16$ and $\lambda = 2$, while the scanned residual
depends only on $\lambda$ and keeps a margin of at least $0.061$. The scan therefore
contributes a margin that does not shrink with the number of removed directions, and the estimate
$\khat$; a set of public multi-direction releases would be needed to show a difference in
detections.

\section{Reproduction}
\label{app:repro}

Code and the saved per-model results are at \url{https://github.com/zlyuan9/Detecting-Abliteration}.
The statistic is implemented in \texttt{experiments/mech.py}. Figures~\ref{fig:scan}
and~\ref{fig:resid}, Table~\ref{tab:models}, and the numbers in Tables~\ref{tab:hardening},
\ref{tab:agreement} and~\ref{tab:fixed} are produced from the saved results by
\texttt{experiments/plot\_paper.py}, which needs no downloads. The controlled-edit study of
Tables~\ref{tab:synth} and~\ref{tab:other} is \texttt{experiments/synth\_scan.py}, which runs in under ten minutes on a
laptop CPU including the download of two models. The fitted strengths at $\khat$ and the
analysis of the KidIkaros residual come from \texttt{experiments/alpha\_check.py} and
\texttt{experiments/diag\_kidikaros.py}, which redownload the models involved. All computation is
on CPU.

\end{document}